\documentclass{article}

\usepackage[preprint]{neurips_2026}

\usepackage[utf8]{inputenc} % allow utf-8 input
\usepackage[T1]{fontenc}    % use 8-bit T1 fonts
\usepackage{hyperref}       % hyperlinks
\usepackage{url}            % simple URL typesetting
\usepackage{booktabs}       % professional-quality tables
\usepackage{amsfonts}       % blackboard math symbols
\usepackage{nicefrac}       % compact symbols for 1/2, etc.
\usepackage{microtype}      % microtypography
\usepackage{xcolor}         % colors
\usepackage{graphicx}       % figures (all images live in figures/)
\usepackage{amsmath}        % equations
\usepackage{amssymb}        % \mathbb, \lesssim, ...
\usepackage{multirow}
\usepackage[rightcaption]{sidecap}
\usepackage[skip=8pt]{parskip}
\usepackage[inline]{enumitem}

\hypersetup{
    colorlinks=true,      % Replaces the default colored boxes with colored text
    urlcolor=blue,        % Color for \href and \url links
    linkcolor=black,      % Color for internal links (sections, figures, etc.)
    citecolor=green       % Color for bibliography citations
}
\title{Does Representation Alignment Make Video Diffusion Models Understand Intuitive Physics Better?}

\author{%David S.~Hippocampus\thanks{Use footnote for providing further information about author (webpage, alternative address)---\emph{not} for acknowledging funding agencies.} \\
  Tuhin Subhra De \thanks{Corresponding author: de.t@northeastern.edu}\\
  Khoury College of Computer Sciences\\
  Northeastern University\\
  Boston, MA\\
  \And
  Ayub Nur \\
  Khoury College of Computer Sciences\\
  Northeastern University\\
  Boston, MA\\
}

\begin{document}

\maketitle

\begin{abstract}

Video diffusion models produce realistic clips that still violate basic physics. VideoREPA addresses this by aligning the token-relation structure of an intermediate CogVideoX layer with a frozen VideoMAEv2 encoder, and reports more physically plausible generations. We ask whether this alignment also changes what the model \emph{represents}, making intuitive-physics information more linearly decodable from the diffusion transformer's activations. Probing a diffusion model on real videos first requires placing each video at a noise level. We find that adding random Gaussian noise lands an order of magnitude farther from the model's trajectory than inversion, and introduces a slight dependence on the noise seed. We compare it with four inversion schemes and adopt the best one for our experiments, although forward noising remains a much cheaper alternative with similar probe performance. We then train linear probes on CogVideoX, VideoREPA, VideoMAEv2 and V-JEPA using two challenging benchmarks, IntPhys~2 and Physion++. On IntPhys~2, all models carry a weak physics signal, and alignment leaves it essentially unchanged. VideoMAEv2, VideoREPA's own teacher, reaches an AUROC of 0.68 against 0.61--0.63 for the diffusion transformers, yet this advantage does not transfer through alignment. On Physion++, all models remain close to chance. Code is available at: \href{https://github.com/detsubh/CS7170-Project}{https://github.com/detsubh/CS7170-Project}

\end{abstract}

\section{Introduction}
\label{sec:intro}

Video diffusion models such as CogVideoX~\cite{yang2025cogvideox}, Wan~\cite{wan2025} and Sora~\cite{openai2024sora} produce clips with high visual fidelity and are increasingly described as candidate ``world simulators''. Their physics, however, remains unreliable: objects pass through each other, change shape, or vanish behind occluders. On Physics-IQ the best model tested scores only 24.1\%, and visual realism does not correlate with physical understanding~\cite{motamed2025physicsiq}. Kang et al.~\cite{kang2025howfar} find that scaling alone does not fix out-of-distribution failures.

A promising remedy is \emph{representation alignment}. REPA~\cite{yu2025repa} regularizes intermediate diffusion-transformer (DiT)~\cite{peebles2023dit} tokens towards the features of a frozen self-supervised encoder. VideoREPA~\cite{zhang2025videorepa} adapts the idea to physics: it fine-tunes CogVideoX with a \emph{Token Relation Distillation} (TRD, Appendix~\ref{app:trd}) loss that matches the spatial and temporal token-similarity structure of DiT block~18 to that of a frozen VideoMAEv2 encoder~\cite{wang2023videomaev2}. It is motivated by a probe showing that CogVideoX features lag far behind VideoMAEv2 on Physion's object-contact prediction~\cite{bear2021physion}, and it reports a 24.1\% gain in physical commonsense on VideoPhy~\cite{bansal2025videophy}. These gains are measured on judged \emph{generations}. Whether alignment changes what the model \emph{represents} about intuitive physics has not been tested. We ask:

\begin{quote}
\emph{Does representation alignment increase the intuitive-physics information that is linearly decodable from a video diffusion model's internal activations, and if so, at which blocks and noise levels? How does the aligned model compare with self-supervised video encoders on the same benchmarks?}
\end{quote}

\paragraph{Why probing a diffusion model is hard.} An encoder maps a video to features in one forward pass, but a DiT does not. Its activations $\mathbf{h}^{\ell}(\mathbf{z}_t,t,\mathbf{c})$ depend on a \emph{noisy} latent $\mathbf{z}_t$, a timestep $t$ and the conditioning $\mathbf{c}$, so a real video must first be placed at noise level $t$. Prior work adds random noise to the clean latent~\cite{kneifl2026physicsactivations,tang2026seeking}. Esmati et al.~\cite{esmati2026invisible} argue that under a deterministic sampler each clean video is reached from one noise sample along one trajectory, so random noise moves the probed state off that path. They run the sampler backwards instead, and find that the decodable physics signal collapses when the recovered trajectory is coarse even though reconstructions still look faithful. How to place a real video on the trajectory is therefore a first-order design decision, and it must be cheap enough for every video of two benchmarks, two 2B-parameter models, and every block and noise level.

Our contributions are threefold:
\begin{enumerate*}[label=(\roman*)]

\item An extensive comparison of probing methodology for video DiTs. It highlights methods followed in previous works like~\cite{tang2026seeking} and~\cite{esmati2026invisible}. Specifically, we compare the standard Gaussian forward noising of diffusion and four DDIM inversion schemes along with different pooling methods over the transformer tokens.

\item Linear probing of some models from the family of generative and self-supervised video encoders depicting their concept representation of intuitive physics on two challenging benchmarks.

\item Analysis of probing performance varying across different noising seeds for video generative models using forward noising (Appendix~\ref{app:seed}).
\end{enumerate*}

\section{Related Work}
\label{sec:related}

\paragraph{Diffusion and flow-based video generation.} Diffusion models~\cite{ho2020ddpm,song2021sde} reverse a Gaussian corruption process; DDIM~\cite{song2021ddim} discretizes the deterministic probability-flow ODE, whose velocity field flow matching~\cite{lipman2023flow} and rectified flow~\cite{liu2023rectified} learn directly. Latent diffusion~\cite{rombach2022ldm} and DiT~\cite{peebles2023dit} move generation into an autoencoder's latent space with a transformer backbone. CogVideoX~\cite{yang2025cogvideox} combines these ideas with a 3D causal VAE, an expert transformer over concatenated text and video tokens, $v$-prediction~\cite{salimans2022progressive} and a zero-terminal-SNR schedule~\cite{lin2024zerosnr}. We study CogVideoX-2B because it is open and is the backbone of VideoREPA.

\paragraph{Physics in video generative models.} Violation-of-expectation (VoE) benchmarks, inspired by infant looking-time studies, pair physically possible and impossible videos. IntPhys~2~\cite{bordes2025intphys2} extends IntPhys~\cite{riochet2022intphys} to four principles (permanence, immutability, spatio-temporal continuity, solidity) in complex photorealistic environments, where its authors find most models at chance and humans near-perfect. Physion~\cite{bear2021physion} instead asks models to \emph{predict} physical outcomes, such as whether two objects will touch. Physion++~\cite{tung2023physionpp} makes the outcome depend on latent mechanical properties (mass, friction, elasticity, deformability) that must be inferred from an observed inference period; there too, all tested models fall far short of humans. Garrido et al.~\cite{garrido2025intuitive} show that V-JEPA detects physics violations zero-shot via a surprise score, while pixel-prediction models and multimodal LLMs stay near chance. Probing studies look inside these models. Joseph et al.~\cite{joseph2026interpreting} find that motion direction becomes decodable only at intermediate depth in video encoders, and Punzo et al.~\cite{punzo2026intuitive} find physics most accessible in intermediate-to-late layers. In video diffusion transformers, intermediate features partially predict physical plausibility~\cite{tang2026seeking} and linearly encode quantities such as speed and gravity~\cite{kneifl2026activations}. Such signals can also guide inference: WMReward~\cite{yuan2026wmreward} uses V-JEPA~2 surprise for Best-of-$N$ search and gradient guidance, while Tang et al.~\cite{tang2026seeking} use a lightweight feature-based verifier for trajectory selection and guidance.

\paragraph{Representation alignment.} REPA~\cite{yu2025repa} maximizes token-wise cosine similarity between projected DiT states of a noisy input and frozen DINOv2 features, and greatly accelerates training. VideoREPA~\cite{zhang2025videorepa} argues that REPA's hard, spatial, from-scratch alignment does not suit fine-tuning pretrained video models, and proposes the softer relational TRD loss (Appendix~\ref{app:trd}). Physics priors from world models can also be injected without alignment, as inference-time rewards from V-JEPA~2 surprise~\cite{yuan2026wmreward} or through predictive post-training~\cite{luo2026ldo}. None of these works measures whether the aligned model's internal physics representation improves, which is the gap we target.

\paragraph{Diffusion inversion.} DDIM inversion~\cite{song2021ddim} runs the sampler backwards, approximating the noise prediction at the unknown next state by the one at the current state, an error that accumulates. Fixed-point methods iterate the implicit inversion equation, with Anderson acceleration (AIDI~\cite{pan2023aidi}), averaged renoising (ReNoise~\cite{garibi2024renoise}) or guided Newton--Raphson steps (GNRI~\cite{samuel2025gnri}). The iteration-free fixed-point estimator (IFE)~\cite{chen2025ife} estimates the fixed point in closed form from the previous step and completes each step with a single network evaluation.

\paragraph{Relevance to vision--language models.} Video VLMs project features from a pretrained visual encoder into a large language model~\cite{liu2023llava,lin2024videollava}. Our baseline encoders belong to the families those VLMs build on. InternVideo2's video encoder is distilled from VideoMAEv2 and aligned with text~\cite{wang2024internvideo2}, and V-JEPA~2 is paired with a language model for video question answering~\cite{assran2025vjepa2}. Yet multimodal LLMs remain near chance on IntPhys~2~\cite{bordes2025intphys2} and on surprise-based violation tests~\cite{garrido2025intuitive}. Linear probing of the frozen encoder shows where this failure arises. If a property is linearly decodable from the encoder, the bottleneck lies in the projection or the language model. If it is not, the lightweight projections most VLMs use are unlikely to recover it. Current backbones fall on both sides of this line. Violation cues are decodable, but outcomes that depend on latent physical properties are not (Physion++). REPA-style alignment is also a close relative of the contrastive and distillation objectives that align vision and language features in VLMs~\cite{radford2021clip}. Our negative result is therefore a caution for VLM pipelines: aligning a vision backbone to a physics-rich teacher did not make physics more decodable in the aligned model.

\section{Method}
\label{sec:method}

Our goal is to understand what a video diffusion transformer (DiT) knows about a natural video, and how that knowledge depends on the way the video is turned into a noisy input. Given a real video, we first push its clean latent toward Gaussian noise, and then read out the DiT's internal activations at several noise levels and depths. We focus on the two processes that carry clean data to noise viz.\ diffusion forward noising and DDIM inversion. We extract features from both, combine them with two feature pooling strategies, and evaluate the resulting representations with linear probes. We begin with the background on diffusion models that the rest of the section relies on.

\subsection{Preliminaries}
\label{sec:prelim}
Video diffusion models such as CogVideoX work on latents $\mathbf{z}_0\in\mathbb{R}^d$ produced by a VAE, and they define a variance-preserving forward process over a discrete set of time-steps. At time-step $t$, the noisy latent is $\mathbf{z}_t=\sqrt{\bar\alpha_t}\,\mathbf{z}_0+\sqrt{1-\bar\alpha_t}\,\boldsymbol{\epsilon}$ with $\boldsymbol{\epsilon}\sim\mathcal{N}(\mathbf{0},\mathbf{I})$, so the signal is gradually replaced by noise as $t$ grows. CogVideoX is trained with $v$-prediction and a zero-terminal-SNR schedule, so the last time-step is pure noise~\cite{yang2025cogvideox,lin2024zerosnr}.

For sampling and inversion we abbreviate $\bar\alpha_k\equiv\bar\alpha_{t_k}$. We also define two step-dependent coefficients, $a_k=\sqrt{\bar\alpha_k/\bar\alpha_{k-1}}$ and $b_k=\sqrt{1-\bar\alpha_k}-a_k\sqrt{1-\bar\alpha_{k-1}}$. The deterministic DDIM sampler~\cite{song2021ddim} then moves from $\mathbf{z}_k$ to $\mathbf{z}_{k-1}$ in one step, and running it backwards, i.e.\ inverting it exactly, amounts to solving the implicit equation
\begin{equation}
\mathbf{z}_k=g_k(\mathbf{z}_k),\qquad g_k(\mathbf{z})=a_k\mathbf{z}_{k-1}+b_k\,\boldsymbol{\epsilon}_\theta(\mathbf{z},t_k).
\label{eq:implicit}
\end{equation}
The difficulty is that the unknown state $\mathbf{z}_k$ appears on both sides, including inside the network, so it cannot be computed directly. Every practical inversion method is therefore a different way of approximating Eq.~\eqref{eq:implicit}.

\subsection{Placing a real video on the trajectory}
\label{sec:extraction}
Starting from the clean latent $\mathbf{z}_0$ of a real video, we want a set of noisy latents $\{\mathbf{z}_{t_k}\}$ that lie on (or close to) the denoising trajectory the model would follow for this video. We compare five ways of obtaining them on a coarse grid of $K{=}100$ steps. Classifier-free guidance is turned off throughout (CFG scale 1), so that the network is only ever conditioned in the same way and the comparison is not confounded by guidance. The five methods are listed below with their cost in network function evaluations (NFE).
\begin{itemize}\setlength\itemsep{2pt}
\item \textbf{Gaussian} (forward noising, 0 NFE): the standard noising formula $\mathbf{z}_{t}=\sqrt{\bar\alpha_t}\mathbf{z}_0+\sqrt{1-\bar\alpha_t}\boldsymbol{\epsilon}^{(s)}$, where we draw a single noise sample $\boldsymbol{\epsilon}^{(s)}$ per video from seed $s$ and reuse it at every $t$. This costs nothing and is distributionally correct, but the resulting points are generally not on the deterministic trajectory that passes through $\mathbf{z}_0$.
\item \textbf{Euler} (naive DDIM inversion, $K$ NFE): the simplest approximation of Eq.~\eqref{eq:implicit}, which evaluates the network at the previous state instead of the unknown current one, giving $\mathbf{z}_k=a_k\mathbf{z}_{k-1}+b_k\boldsymbol{\epsilon}_\theta(\mathbf{z}_{k-1},t_k)$.
\item \textbf{Heun} ($2K{-}1$ NFE): a second-order refinement. An Euler step first predicts the next state, and a corrector then averages the noise estimates at the two endpoints. The final step has no corrector, following~\cite{esmati2026invisible}.
\item \textbf{Fixed-point iteration} ($NK$ NFE): instead of one substitution, we solve Eq.~\eqref{eq:implicit} iteratively with $\mathbf{z}_k^{(n+1)}=g_k(\mathbf{z}_k^{(n)})$, starting from $\mathbf{z}_k^{(0)}=\mathbf{z}_{k-1}$~\cite{pan2023aidi,garibi2024renoise}. We try $N\in\{2,4\}$ iterations per step.
\item \textbf{Iteration Free Estimate (IFE)} ($K$ NFE)~\cite{chen2025ife}: this method rewrites the noise prediction through the data prediction, $\hat{\mathbf{z}}_0(\mathbf{z}_k)=\mathbf{z}_0+\mathbf{e}_k$, where $\mathbf{e}_k$ is the error of the model's clean-data estimate relative to the true $\mathbf{z}_0$. Eq.~\eqref{eq:implicit} then becomes $\mathbf{z}_k=r_k\mathbf{z}_{k-1}+\eta_k\sqrt{\bar\alpha_k}(\mathbf{z}_0+\mathbf{e}_k)$, with $r_k=\sqrt{1-\bar\alpha_k}/\sqrt{1-\bar\alpha_{k-1}}$ and $\eta_k=1-r_k/a_k$. The only unknown is now $\mathbf{e}_k$, which IFE replaces by the previous step's error $\mathbf{e}_{k-1}$, a quantity we can already compute. This yields a good initial guess $\hat{\mathbf{z}}_k$, and a single network call then gives the final update $\mathbf{z}_k=g_k(\hat{\mathbf{z}}_k)$. It therefore costs the same as Euler but is considerably more careful about the implicit term.
\end{itemize}

\paragraph{Reference trajectory and error.} To judge how faithful each method is, we need a reference $\{\mathbf{z}^\star_t\}$. We obtain it with naive inversion (Euler) on the finest grid the schedule allows, namely 1000 steps, one per training timestep. This trajectory is practically closest to the reverse velocity field trajectory that the model would take to reach the noise from clean data and retrace it to create the data exactly. Hence, we refer to this as \textit{True trajectory}. Since every coarser grid is a subset of this one, each method can be compared with the reference at exactly the same time-steps. We measure the relative error $\mathcal{E}(t)=\|\hat{\mathbf{z}}_t-\mathbf{z}^\star_t\|_2/\|\mathbf{z}^\star_t\|_2$ at each step, and summarize it by its mean over the grid, $\bar{\mathcal{E}}$. Since a small latent error does not necessarily mean a good output, we add an output-side check: we run DDIM sampling from each method's terminal latent back along the same grid, decode the result with the VAE, and compute the PSNR against the input video. As an upper bound, we also report \emph{VAE only}, the PSNR obtained by simply encoding and decoding the video, which is the best any method can reach.

\subsection{Feature representation}
\label{sec:features}
We experiment with two methods to pool the feature tokens obtained from the models for linear probing. The \textit{Collapsed} features are simply averaged over all video tokens, giving a $D$-dimensional vector with no explicit notion of space or time, where $D$ is the dimension of the token. The other one is \textit{Temporal}. These features retain some of the temporal structure. We fuse the tokens by a fixed strided pooling across the temporal axis and full pooling over the spatial axes. This gives rise to an $N\times D$-dimensional vector, where $N$ is the dimension of the fused temporal axis. This keeps a coarse picture of how the video evolves over time, which collapsed features discard.

Even though we compare the five methods as mentioned above, we keep the Gaussian forward noising and an inversion method for extracting features under two noising modes. In the \emph{Forward} mode, we apply Gaussian noising at 10 uniformly sampled noise time-steps, using a fixed seed so that results are reproducible. In the \emph{Inverse} mode, we run the inversion on the 100-step grid and record the activations. To compare the two modes fairly, we report both on a common axis, the noise level in percent.
\section{Experiments}
\label{sec:experiments}

\subsection{Models}
\label{sec:models}
We probe \textbf{CogVideoX-2B}~\cite{yang2025cogvideox} and \textbf{VideoREPA-2B}~\cite{zhang2025videorepa}. VideoREPA shares CogVideoX's VAE, text encoder, noise schedule and 30-block transformer; only the transformer weights differ, fine-tuned with TRD at block~18 towards VideoMAEv2. Any difference in our probes is therefore attributable to alignment fine-tuning. For both of them, each video is represented by 49 uniformly sampled frames at $480\times720$ resolution. The VAE compresses these into 13 latent frames, which is the sequence the DiT sees. As non-generative references we probe two frozen encoders, without a noise axis. \textbf{VideoMAEv2}~\cite{wang2023videomaev2} is the ViT-B checkpoint VideoREPA uses as its alignment teacher. It samples the same 49 frames as CogVideoX, and encodes them at $160{\times}240$, giving 24 temporal token slices. \textbf{V-JEPA}~\cite{bardes2024vjepa} is also a potential teacher for VideoREPA as mentioned in their work. It is the ViT-L/16 target encoder (24 blocks) receiving 16 uniformly sampled frames at $224{\times}224$, giving 8 temporal slices. We record every block's output and pool it as previously mentioned with a fixed stride of 4.

\subsection{Inverse sampling}
\label{sec:setup}
\begin{figure}[t]
\centering
\includegraphics[width=0.86\linewidth]{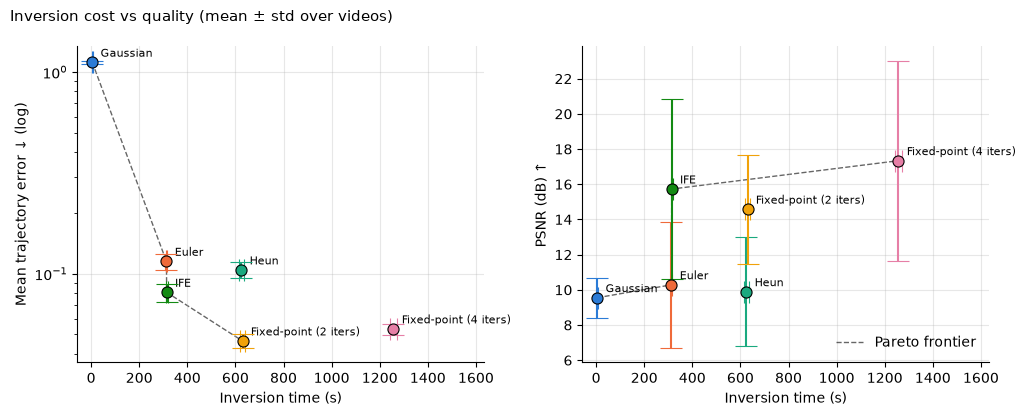}
\caption{Inversion cost versus quality (mean $\pm$ std over videos). Left: mean trajectory error. Right: PSNR of the video regenerated from the inverted noise. Dashed lines are Pareto frontiers.}
\label{fig:cost}
\end{figure}

\paragraph{Dataset.} For comparing inversion trajectory details, we choose OpenVid-1M~\cite{openvid-1M}. This dataset contains 1M natural text and video pairs. VideoREPA was fine-tuned on this. Since obtaining the true trajectory (1000-step Euler inversion) and the other five methods are computationally expensive, we only use a subset of 10 video--text pairs for these experiments.
\paragraph{Suitable method.} Gaussian noising lands an order of magnitude off the reference ($\bar{\mathcal{E}}{=}1.128$, about $13.6\times$ IFE's error; Table~\ref{tab:inversion}). Its error grows as $\sqrt{2(1-\bar\alpha_t)}$ because an independent draw is uncorrelated with the noise the model associates with the video (Appendix~\ref{app:traj}). Among 100-NFE methods, IFE cuts Euler's error by 30\%, and it also beats Heun by 22\% at half the cost. Fixed-point inversion with $N{=}2$ is the most accurate ($0.048$), but it costs twice as much, and $N{=}4$ does not help ($0.054$), consistent with non-monotone fixed-point convergence~\cite{chen2025ife}. The ordering holds at every timestep (Fig.~\ref{fig:app_err_t}). Lower trajectory error does not guarantee better reconstruction (Fig.~\ref{fig:cost}, right). Euler and Heun regenerate videos at about the PSNR of no inversion, despite a ten-times-lower trajectory error. IFE (15.8\,dB) matches reconstruction from the reference itself (16.1\,dB), which is limited by sampling back on a 100-step grid (VAE ceiling: 32.8\,dB). IFE is the only method on both Pareto frontiers at Euler's cost (about 5\,min per video), so we use it for all inverse-noising experiments.

\begin{table}[t]
\centering
\small
\caption{Inversion methods of CogVideoX-2B on 10 videos from the OpenVid-1M dataset ($K{=}100$, mean $\pm$ std over 10 videos). Errors are relative to the True trajectory. The PSNR values are of the videos reconstructed from the terminal latent. Time is wall-clock seconds per video (refer to Appendix \ref{app:compute}). Best inversion method per column in bold. \emph{VAE only} is a video encoding--decoding round trip.}
\label{tab:inversion}
\setlength{\tabcolsep}{7pt}
\begin{tabular}{lcccc}
\toprule
Method & NFE & Time (s) & Mean err.\ $\bar{\mathcal{E}}\downarrow$ & PSNR (dB) $\uparrow$ \\
\midrule
Gaussian (no inv.) & 0 & 6 & 1.128 $\pm$ 0.019 & 10.0 $\pm$ 1.4 \\
Euler & \textbf{100} & 315 & 0.118 $\pm$ 0.008 & 8.2 $\pm$ 2.2 \\
Heun & 200 & 629 & 0.107 $\pm$ 0.007 & 8.1 $\pm$ 1.8 \\
IFE~\cite{chen2025ife} & \textbf{100} & 315 & 0.083 $\pm$ 0.007 & 15.8 $\pm$ 4.3 \\
Fixed-point ($N{=}2$) & 200 & 632 & \textbf{0.048} $\pm$ 0.003 & 13.3 $\pm$ 3.0 \\
Fixed-point ($N{=}4$) & 400 & 1261 & 0.054 $\pm$ 0.004 & \textbf{16.9} $\pm$ 6.5 \\
\midrule
VAE only & -- & -- & -- & 32.8 $\pm$ 5.0 \\
\bottomrule
\end{tabular}
\end{table}

\subsection{Probes on intuitive physics}
\paragraph{Benchmarks.} For linear probing we go with two challenging intuitive physics datasets: IntPhys~2~\cite{bordes2025intphys2} and Physion++~\cite{tung2023physionpp}. IntPhys 2 contains 1{,}012 videos from 253 scenes. It is based on the idea of Violation of Expectation (VoE). Each scene has two possible and two impossible videos violating one of four principles, Continuity, Immutability, Permanence or Solidity. The target is possible versus impossible. Physion++ extends the Physion benchmark with outcomes that depend on latent physical properties of the objects shown in the videos. E.g.,\ mass as a latent property might make a tile heavier than the other, or high friction may make an object slide less. It is based on the idea of Object Contact Predictability (OCP). The first segment of the video consists of certain actions which semantically and indirectly depict the latent property of two objects. In the subsequent segment the model must predict if the two objects make contact. Due to computational constraints, we experiment only with half of the total videos in the benchmark. We take half the number of videos serially from each of the categories for our experiments, totaling 784 videos (400 for training + 384 for testing).

\begin{SCfigure}[0.5][htbp] % [0.5]
\centering
\includegraphics[width=0.65\linewidth]{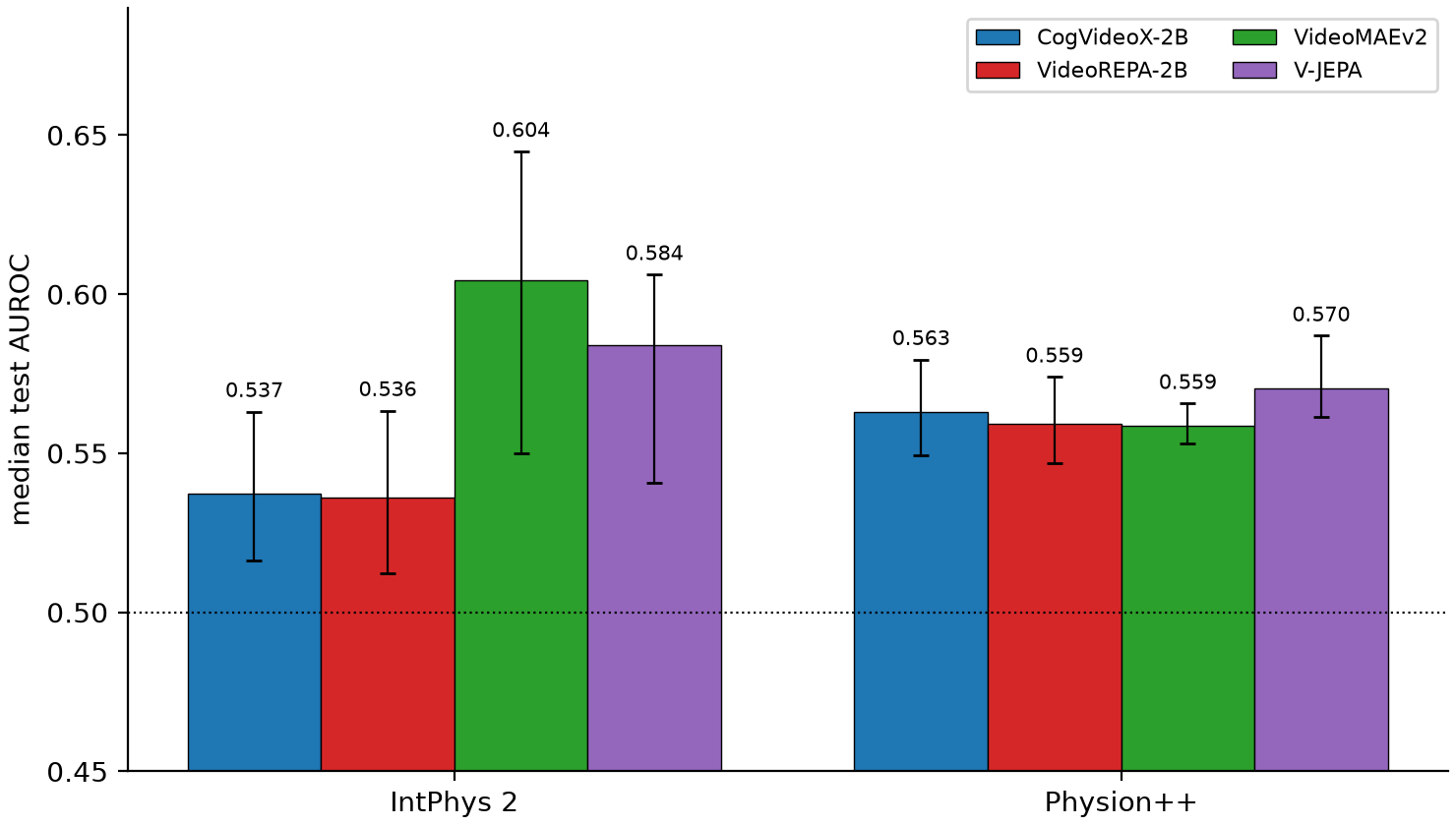}
\caption{Median test AUROC over all linear probes of each model on IntPhys 2 and Physion++ (temporal features; DiTs: all blocks and noise levels, inverse noising; encoders: all blocks). Error bars span the interquartile range (25th--75th percentile) of the probes. Dotted line: chance (0.5).}
\label{fig:overall-bargraph}
\end{SCfigure}

\paragraph{Linear probes and overall comparison.} Each probe is a binary classifier mapping from feature dimension to the binary outcome space. Probes are trained for each layer (and noise levels for DiTs) of the models. On IntPhys~2 there is no standard test split, so we use 4-fold cross-validation grouped by scene, so that all videos of a scene share a fold and every condition is spread over the folds. On Physion++ we train on the benchmark's readout split and test on its test split. We report test accuracy and Area under the Receiver Operating Characteristic curve (AUROC). In order to refrain our metrics from attracting noisy values possibly generated from high noise levels of DiTs we report the median test metric instead of the mean, and the best probes among all, in our experiments.

Figure~\ref{fig:overall-bargraph} summarizes probe quality without selecting the best probe, showing the median test AUROC over all probes of each model. Every model is above chance on both benchmarks, so physical plausibility is linearly decodable from all of them to some degree. On IntPhys~2 the video encoders are clearly ahead with VideoMAEv2 in the lead against CogVideoX-2B and VideoREPA-2B. The DiT medians sit close to chance. On Physion++ the models are much closer, with overlapping interquartile ranges, so we see no reliable separation there. Because the DiT medians are taken over all blocks and noise levels, they include many weak probes.

\paragraph{Forward vs Inverse noising for DiTs.} Since probes are selected by test AUROC, we compare forward and inverse noising on that metric. Inverse noising matches or exceeds forward noising in AUROC for both models on both benchmarks as seen in Table~\ref{tab:forward_vs_inverse}. On IntPhys~2 it gives $0.614$ vs.\ $0.613$ for CogVideoX-2B and $0.625$ vs.\ $0.619$ for VideoREPA-2B, and on Physion++ it ties for CogVideoX-2B and improves VideoREPA-2B from $0.603$ to $0.614$. The margins are small and within the fold-wise standard deviations on IntPhys~2, so we do not claim a large gain. Accuracy is mixed, with forward noising ahead in some cases. We nonetheless adopt inverse noising with IFE as our default for further experiments. It is competitive or better in AUROC, and it is deterministic. IFE inversion places each video on its own denoising trajectory, so the features do not depend on a noise seed, whereas forward noising uses a single random draw per video.

\begin{table}[!ht]
\centering
\caption{Best linear probe of the video DiTs with forward (Gaussian) vs inverse (DDIM) noising (temporal features), selected by test AUROC. Probe = DiT block and noise level. IntPhys 2 values are mean $\pm$ std over the cross-validation folds. The best value per column is in bold.}
\label{tab:forward_vs_inverse}
\resizebox{\linewidth}{!}{%
\begin{tabular}{llcccccc}
\toprule
 &  & \multicolumn{3}{c}{IntPhys 2} & \multicolumn{3}{c}{Physion++}\\
\cmidrule(lr){3-5} \cmidrule(lr){6-8}
Model & Mode & Accuracy & AUROC & Probe & Accuracy & AUROC & Probe\\
\midrule
CogVideoX-2B & Forward & 0.580 $\pm$ 0.011 & 0.613 $\pm$ 0.024 & L9, 60\% & \textbf{0.581} & 0.619 & L8, 40\%\\
 & Inverse & 0.592 $\pm$ 0.014 & 0.614 $\pm$ 0.019 & L9, 30\% & 0.562 & \textbf{0.619} & L29, 0\%\\
VideoREPA-2B & Forward & \textbf{0.617 $\pm$ 0.023} & 0.619 $\pm$ 0.022 & L15, 50\% & 0.578 & 0.603 & L15, 0\%\\
 & Inverse & 0.591 $\pm$ 0.026 & \textbf{0.625 $\pm$ 0.038} & L9, 40\% & 0.576 & 0.614 & L11, 90\%\\
\bottomrule
\end{tabular}
}
\end{table}

\paragraph{Temporal vs Collapsed features.} As evident in Table~\ref{tab:temporal_vs_collapsed}, temporal pooling consistently outperforms collapsed pooling on IntPhys~2. For all four models, temporal features give higher accuracy and AUROC (e.g., $0.581\to0.625$ for VideoREPA-2B and $0.643\to0.676$ for VideoMAEv2). The gains are of similar size to the fold-wise standard deviations, so we read them as a consistent trend across models rather than a large effect in any single one. On Physion++ the picture is more mixed. Temporal features match or slightly improve AUROC for every model, but accuracy is split. This suggests that preserving coarse temporal ordering helps physical plausibility judgments, which depend on how a scene evolves, and that averaging over all tokens discards part of that signal. We therefore use temporal features as our default in the remaining experiments.

\begin{table}[t]
\centering
\caption{Best linear probe of every model with temporal vs collapsed features, selected by test AUROC. The DiTs use inverse-noised activations. Probe = block and noise level (DiTs) or block/number of blocks (encoders). IntPhys 2 values are mean $\pm$ std over the cross-validation folds.}
\label{tab:temporal_vs_collapsed}
\resizebox{\linewidth}{!}{%
\begin{tabular}{llcccccc}
\toprule
 &  & \multicolumn{3}{c}{IntPhys 2} & \multicolumn{3}{c}{Physion++}\\
\cmidrule(lr){3-5} \cmidrule(lr){6-8}
Model & Feature & Accuracy & AUROC & Probe & Accuracy & AUROC & Probe\\
\midrule
CogVideoX-2B & Temporal & 0.592 $\pm$ 0.014 & 0.614 $\pm$ 0.019 & L9, 30\% & 0.562 & 0.619 & L29, 0\%\\
 & Collapsed & 0.564 $\pm$ 0.032 & 0.581 $\pm$ 0.032 & L9, 40\% & 0.599 & 0.613 & L17, 0\%\\
VideoREPA-2B & Temporal & 0.591 $\pm$ 0.026 & 0.625 $\pm$ 0.038 & L9, 40\% & 0.576 & 0.614 & L11, 90\%\\
 & Collapsed & 0.566 $\pm$ 0.026 & 0.581 $\pm$ 0.027 & L9, 30\% & 0.583 & 0.605 & L17, 0\%\\
VideoMAEv2 & Temporal & 0.646 $\pm$ 0.021 & 0.676 $\pm$ 0.030 & L8/12 & 0.565 & 0.581 & L8/12\\
 & Collapsed & 0.605 $\pm$ 0.047 & 0.643 $\pm$ 0.047 & L8/12 & 0.562 & 0.576 & L2/12\\
V-JEPA & Temporal & 0.599 $\pm$ 0.022 & 0.619 $\pm$ 0.019 & L14/24 & 0.544 & 0.596 & L23/24\\
 & Collapsed & 0.580 $\pm$ 0.027 & 0.592 $\pm$ 0.018 & L15/24 & 0.549 & 0.595 & L21/24\\
\bottomrule
\end{tabular}
}
\end{table}

\subsection{In-depth analysis of intuitive physics}
We investigate the variation in the performance of the probe across different layers of all the models. This is extended to sweep over various noise levels of DiTs. We also highlight the models' results on benchmark's video categories.
\begin{figure}[!ht]
\centering
\includegraphics[width=0.8\linewidth]{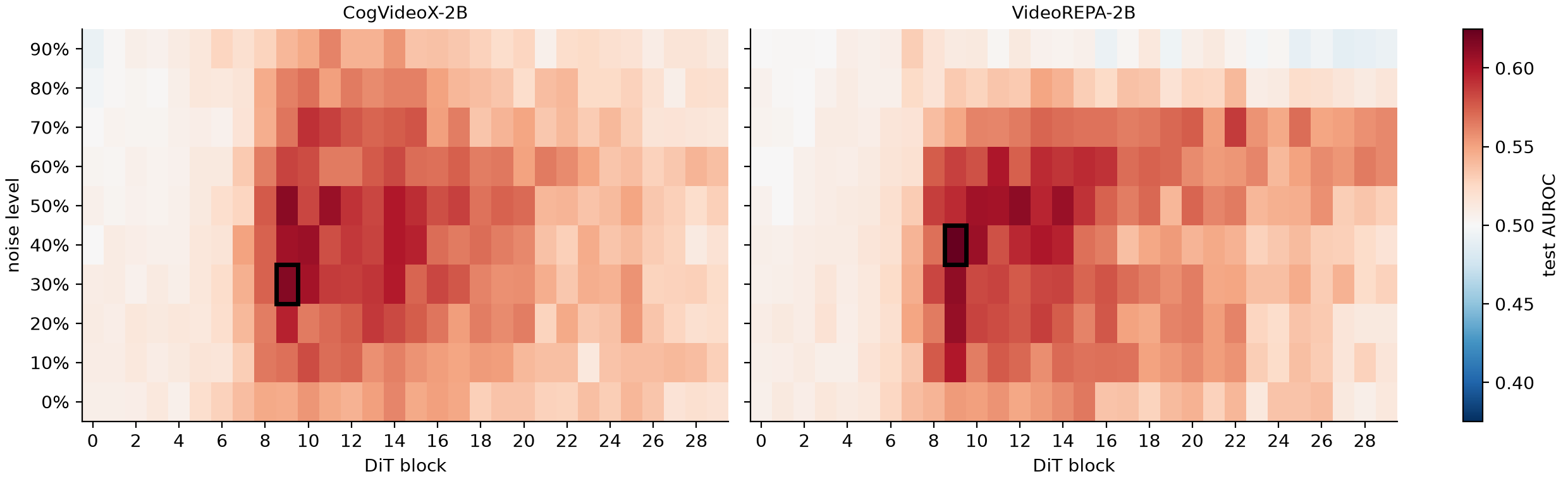}
\caption{IntPhys 2: Test AUROC of linear probes on CogVideoX-2B (left) and VideoREPA-2B (right) by DiT block and noise level, inverse noising, temporal features, on a shared color scale. Red is above chance (0.5), blue below. Boxes mark each model's best probe.}
\label{fig:heat_phys2}
\end{figure}

\begin{figure}[!ht]
\centering
\includegraphics[width=0.8\linewidth]{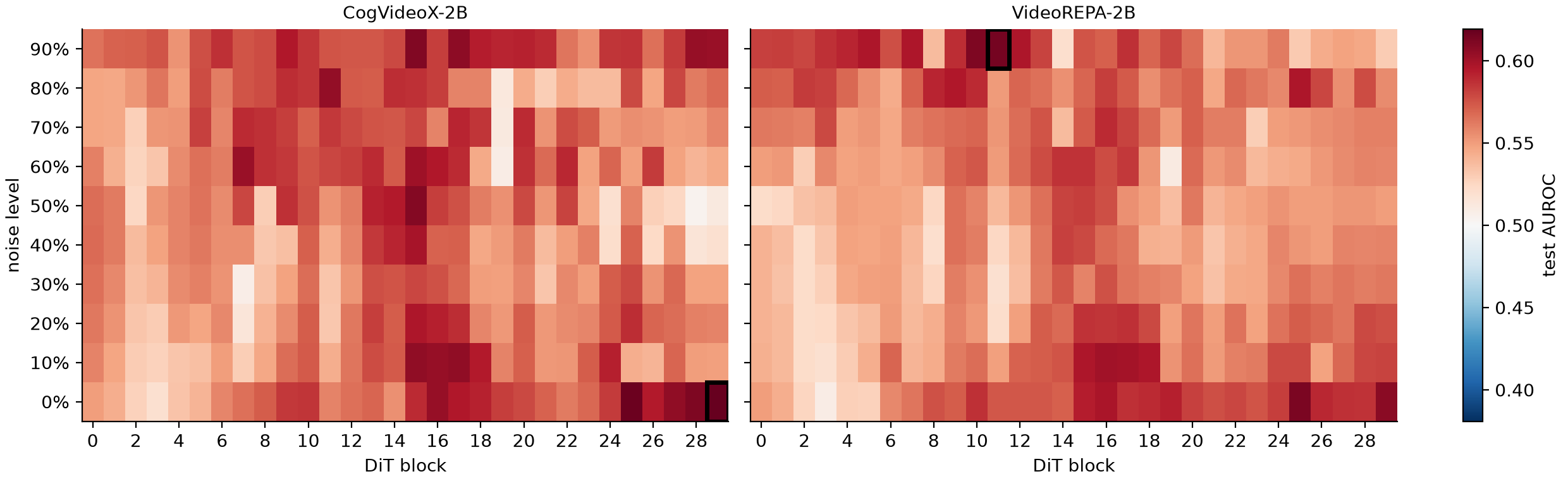}
\caption{Physion++: Test AUROC of linear probes on CogVideoX-2B (left) and VideoREPA-2B (right) by DiT block and noise level, inverse noising and temporal features, on a shared color scale. Red is above chance (0.5), blue below. Boxes mark each model's best probe.}
\label{fig:heat_physion}
\end{figure}

\paragraph{Where does physics live?}Figures~\ref{fig:heat_phys2} and~\ref{fig:heat_physion} show test AUROC for every block and noise level. On IntPhys~2 the signal is concentrated, with probes near chance in early blocks and at high noise, and a band of above-chance probes begins abruptly at block 9 and covers the middle of the network at low to intermediate noise. Both DiTs have their best probe at block 9, despite their different training. On Physion++ the landscape is flat and irregular, with almost every cell above chance but no well-defined region, and the best probes lie in different places for the two models. We suspect this reflects the difficulty of the benchmark, which involves latent object properties that must be inferred from interactions and that linear probes may be too weak to capture.

\begin{figure}[t]
\centering
\includegraphics[width=\linewidth]{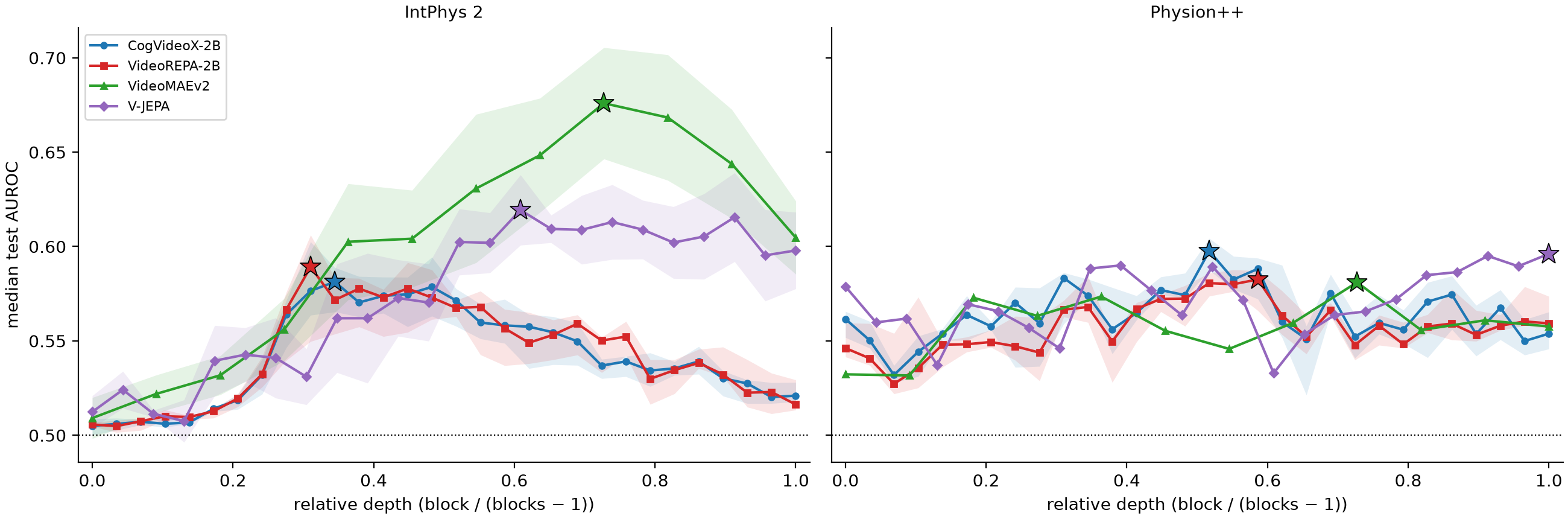}
\caption{Median test AUROC of the linear probes per block, against relative depth so that models with different numbers of blocks align. Stars mark each model's best block. Dotted line: chance (0.5). Shading for CogVideoX-2B and VideoREPA-2B shows the interquartile range (25th--75th percentile) over noise levels; for VideoMAEv2 and V-JEPA (one probe per block) ±1 std over the cross-validation folds. IntPhys 2 (left) and Physion++ (right).}
\label{fig:layerwise-all-models}
\end{figure}

Figure~\ref{fig:layerwise-all-models} shows probe performance against relative depth, since the models have 12 to 30 layers. On IntPhys~2 all models start at chance and improve with depth. The DiTs peak about a third of the way through and then decline toward chance, which might suggest that the final layers specialize in denoising rather than in physical plausibility. VideoMAEv2 peaks much later and reaches clearly higher AUROC, while V-JEPA stays comparatively strong through the last blocks. On Physion++ the curves are flat and noisy with no clear depth trend.

\begin{table}[t]
\centering
\caption{Linear-probe test AUROC per physics condition for every model (temporal features and inverse noising). Median and best over all probes (all layers, and all noise levels for the DiTs) are shown. Average rows give the mean over the benchmark's conditions. The best model per row and group is in bold.}
\label{tab:category_performance}
\resizebox{\linewidth}{!}{%
\begin{tabular}{llcccccccc}
\toprule
 & & \multicolumn{4}{c}{Median probes} & \multicolumn{4}{c}{Best probes}\\
\cmidrule(lr){3-6} \cmidrule(lr){7-10}
Dataset & Condition & CogX & REPA & MAE2 & VJEPA & CogX & REPA & MAE2 & VJEPA\\
\midrule
IntPhys 2 & Continuity & 0.566 & 0.565 & \textbf{0.667} & 0.625 & 0.710 & 0.725 & \textbf{0.733} & 0.677\\
 & Immutability & 0.539 & 0.539 & \textbf{0.670} & 0.603 & 0.643 & 0.645 & \textbf{0.759} & 0.663\\
 & Permanence & 0.536 & 0.534 & \textbf{0.645} & 0.614 & 0.631 & 0.634 & \textbf{0.742} & 0.683\\
 & Solidity & 0.523 & 0.522 & \textbf{0.525} & 0.523 & 0.555 & \textbf{0.555} & 0.538 & 0.544\\
\cmidrule(l){2-10}
 & Average & 0.541 & 0.540 & \textbf{0.627} & 0.591 & 0.635 & 0.640 & \textbf{0.693} & 0.642\\
\midrule
Physion++ & Bouncy platform & 0.506 & 0.501 & 0.465 & \textbf{0.524} & 0.672 & \textbf{0.684} & 0.543 & 0.598\\
 & Bouncy wall & \textbf{0.611} & 0.598 & 0.548 & 0.610 & \textbf{0.788} & 0.762 & 0.678 & 0.725\\
 & Cloth-hang & \textbf{0.593} & 0.584 & 0.543 & 0.570 & \textbf{0.723} & 0.714 & 0.591 & 0.691\\
 & Cloth-hit & 0.585 & 0.573 & 0.607 & \textbf{0.656} & 0.748 & 0.747 & 0.715 & \textbf{0.769}\\
 & Friction cloth & 0.597 & 0.630 & 0.635 & \textbf{0.686} & 0.821 & \textbf{0.855} & 0.671 & 0.792\\
 & Friction collision & 0.481 & 0.469 & 0.552 & \textbf{0.604} & 0.738 & 0.650 & 0.704 & \textbf{0.746}\\
 & Friction platform & 0.546 & 0.544 & 0.544 & \textbf{0.560} & 0.746 & \textbf{0.778} & 0.710 & 0.675\\
 & Mass collision & 0.584 & 0.625 & 0.643 & \textbf{0.647} & 0.800 & \textbf{0.804} & 0.761 & 0.757\\
 & Dominoes & \textbf{0.506} & 0.485 & 0.474 & 0.400 & \textbf{0.649} & 0.645 & 0.610 & 0.528\\
 & Water-push & \textbf{0.727} & 0.721 & 0.678 & 0.713 & 0.840 & \textbf{0.902} & 0.746 & 0.836\\
\cmidrule(l){2-10}
 & Average & 0.574 & 0.573 & 0.569 & \textbf{0.597} & 0.753 & \textbf{0.754} & 0.673 & 0.712\\
\bottomrule
\end{tabular}
}
\end{table}

\paragraph{Categorical analysis.}Table~\ref{tab:category_performance} breaks the results down by physics condition. On IntPhys~2, VideoMAEv2 is best on almost every condition and on average, for both median and best probes, while the DiTs are clearly behind. Solidity is hard for all models, with median probes at chance, whereas Continuity, Immutability and Permanence are much more decodable. On Physion++ no model dominates. Median probes are best for V-JEPA on average, but the best probes of the two DiTs match or beat the encoders (CogVideoX-2B and VideoREPA-2B are nearly tied), and the leader changes from condition to condition. The gap between median and best probes is also much larger for the DiTs, which fits the earlier finding that their performance depends strongly on the block and noise level chosen.

\subsection{Does representation alignment help?}
\label{sec:res_alignment}
\begin{figure}[!ht]
\centering
\includegraphics[width=0.8\linewidth]{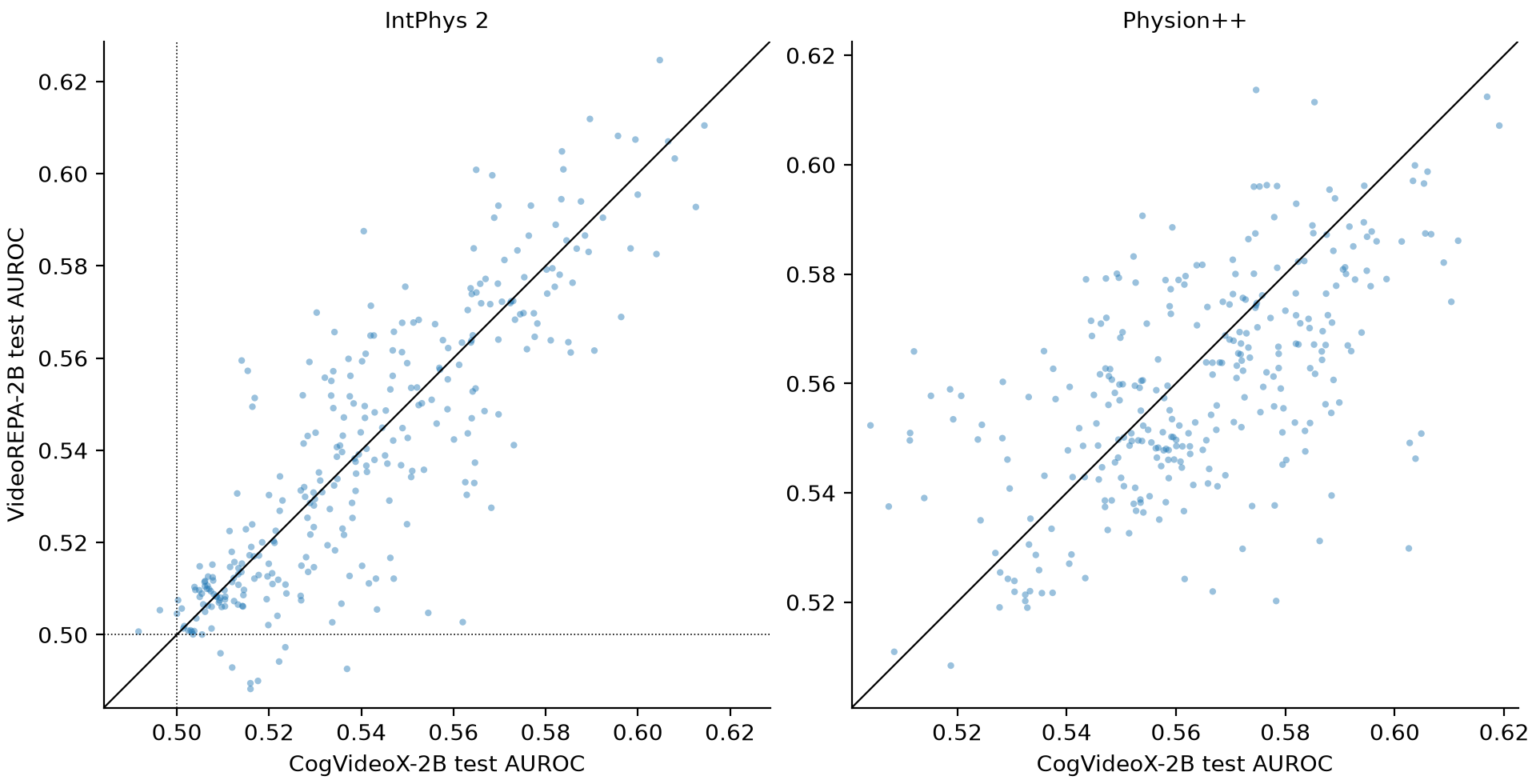}
\caption{Test AUROC of VideoREPA-2B vs CogVideoX-2B over matched probes (same noise level and DiT block). Points above the diagonal favor VideoREPA-2B; dotted lines: chance (0.5). IntPhys 2: VideoREPA-2B win rate 45.7\%, CogVideoX-2B 54.3\%; $R^2$ = 0.86. Physion++: VideoREPA-2B win rate 34.3\%, CogVideoX-2B 65.7\%; $R^2$ = 0.59.}
\label{fig:scatter}
\end{figure}

Figure~\ref{fig:scatter} compares VideoREPA-2B and CogVideoX-2B probe by probe, matching them by noise level and DiT block. On IntPhys~2 the two models are strongly correlated ($R^2=0.86$), and the points lie close to the diagonal with neither model clearly ahead. A probe that works well in one model therefore tends to work well in the other at the same depth and noise level, which is consistent with the shared peak at block 9 in Figure~\ref{fig:heat_phys2}. On Physion++ the relationship is weaker ($R^2=0.59$) and CogVideoX-2B wins more often. This fits the irregular Physion++ heatmaps, where AUROC varies from cell to cell without a stable structure. Hence, representation alignment does not help DiTs to effectively represent intuitive physics inside them. The performances of the baseline DiT and its fine-tuned counterpart are almost indistinguishable.

\section{Conclusion and Future Work}
\label{sec:conclusion}

We asked whether VideoREPA's representation alignment makes intuitive physics more linearly decodable inside a video diffusion model, and how far the aligned model remains from its teacher. We find no reliable benefit from alignment, as CogVideoX-2B and VideoREPA-2B behave almost alike when compared probe by probe. On IntPhys~2, the teacher VideoMAEv2 stays clearly ahead of both, so its advantage did not carry over to the aligned model. On Physion++, all models remain close to chance, and the DiTs are not behind the teacher. Within the DiTs, the IntPhys~2 signal lives mainly in the middle blocks at low to intermediate noise and fades towards the final layers, whereas Physion++ shows no clear location. Preserving temporal structure in the features helps over collapsing them on IntPhys~2, with mixed results on Physion++. For probing, IFE inversion follows the model's trajectory far more closely than forward noising and does not depend on a noise seed. However, this translates into only a marginal gain in probe performance, while inversion costs over ten times the GPU hours (Appendix Table~\ref{tab:compute}). We therefore consider forward noising the more practical choice, accepting a slight sensitivity to the seed. It should be used up to certain noise levels from which the exact form of data is recoverable.

\paragraph{Limitations.} We probe pooled features, which risks missing token-to-token relations; the near-chance performance may partly result from that. Due to computational constraints, we were able to experiment only with the 2B parameter version of the DiTs. The lighter-parameterized scenario can be the cause of near chance performance on these benchmarks as opposed to the untested 5B parameter one. Null text conditioning is used to obtain the DiT representations as the benchmarks do not have natural captions for the videos. This might make the text-to-video generative models less capable of expressing the encoded information about the videos. The encoders see different inputs from the DiTs (V-JEPA: 16 frames; VideoMAEv2: 48 frames; DiTs: 49 frames), so brief violations can fall between V-JEPA's sampled frames.

\paragraph{Future work.} An interesting direction of future research will be to experiment with representation autoencoders. Recently developed models for video generation with representation autoencoders~\cite{videorae} can result in higher performance than traditional diffusion-based models on VAE spaces, since their latent spaces are trained for learning representations rather than reconstruction. The idea of representation alignment or TRD used in VideoREPA is very analogous to Central Kernel Alignment (CKA)~\cite{kornblith2019cka}. Following the Platonic Representation Hypothesis~\cite{prh}, it would be worth testing kernel-based similarities between representations of large video self-supervised encoder models and DiTs, if they occur naturally.

\section*{Acknowledgment} This research was part of an AI seminar course in video understanding. We thank the course instructor, Prof. Lorenzo Torresani, for his feedback and suggestions on this work. 
\bibliographystyle{abbrv}
\bibliography{references}
%%%%%%%%%%%%%%%%%%%%%%%%%%%%%%%%%%%%%%%%%%%%%%%%%%%%%%%%%%%%

\appendix

\section{Additional inversion results}
\label{app:inversion}
\begin{figure}[!ht]
\centering
\includegraphics[width=0.9\linewidth]{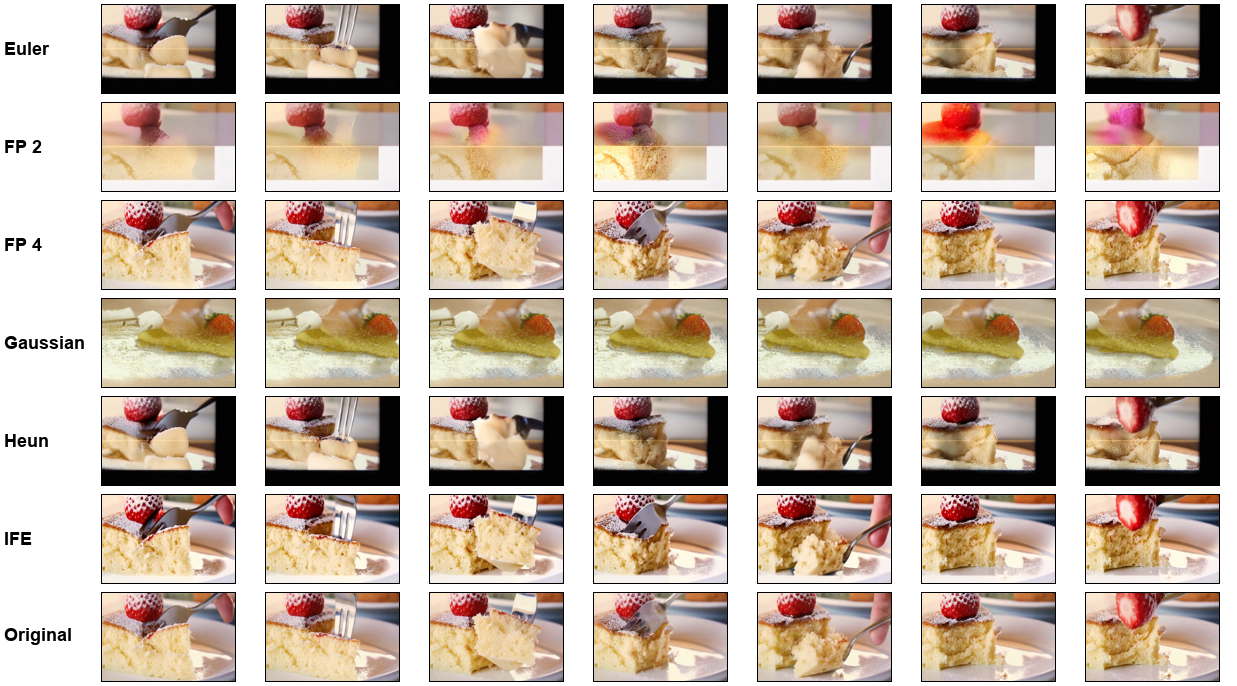}
\caption{Video of a cake reconstructed by Gaussian forward noising and other DDIM inversion methods on the OpenVid-1M dataset. We set text CFG scale to 1.}
\label{fig:app_recon2}
\end{figure}

\begin{figure}[!ht]
\centering
\includegraphics[width=0.9\linewidth]{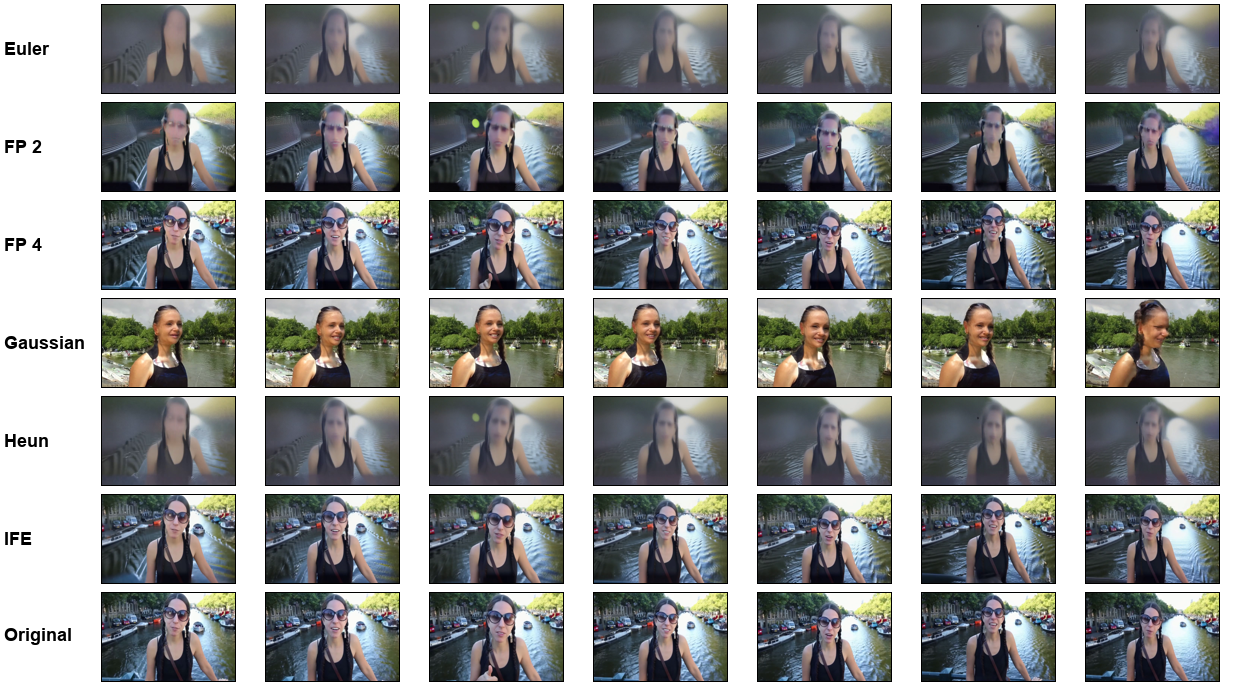}
\caption{Video of a woman reconstructed by Gaussian forward noising and other DDIM inversion methods on the OpenVid-1M dataset. We set text CFG scale to 1.}
\label{fig:app_recon1}
\end{figure}

All inversions return slightly under-dispersed terminal noise with small residual spatial and temporal correlations (Table~\ref{tab:app_timesteps}). Fixed-point inversion is closest to an isotropic Gaussian. We also present some of the reconstructed videos using the five methods compared in Table~\ref{tab:inversion}. Figure~\ref{fig:app_recon1} and Figure~\ref{fig:app_recon2} show some videos from the OpenVid-1M dataset reconstructed from the terminal latent.

\begin{SCfigure}[0.6][htbp] % [0.5]
\centering
\includegraphics[width=0.65\linewidth]{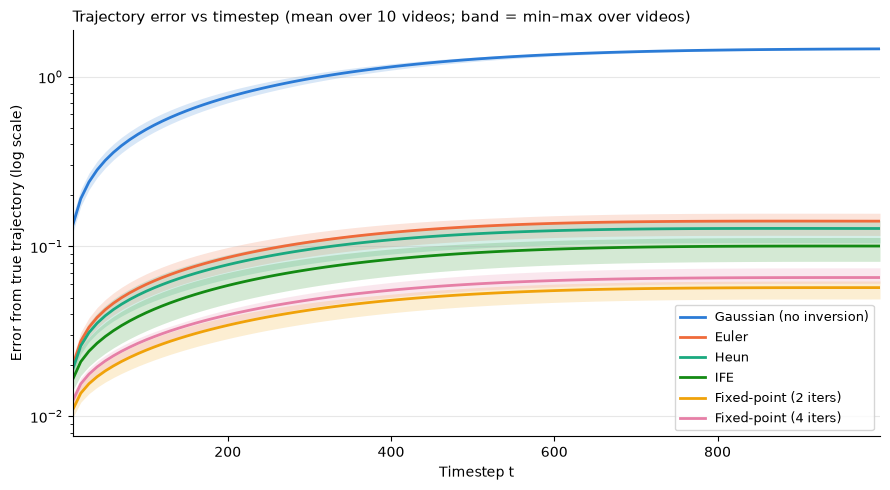}
\caption{Relative trajectory error versus timestep (mean over 10 videos; band = min--max over videos). The ordering Gaussian $\gg$ Euler $>$ Heun $>$ IFE $>$ fixed-point ($N{=}4$) $>$ fixed-point ($N{=}2$) holds at every $t$. IFE has the widest spread across videos.}
\label{fig:app_err_t}
\end{SCfigure}

\begin{table}[!ht]
\centering
\small
\caption{Left: relative trajectory error at selected timesteps. Right: statistics of the inverted terminal noise (target for $\mathcal{N}(\mathbf{0},\mathbf{I})$: std $1$, correlations $0$). Mean over 10 videos; best inversion method in bold.}
\label{tab:app_timesteps}
\begin{tabular}{lcccc|ccc}
\toprule
 & \multicolumn{4}{c|}{Trajectory error $\downarrow$} & \multicolumn{3}{c}{Terminal noise} \\
Method & $t{=}100$ & $300$ & $500$ & $999$ & Std & Spatial corr. & Temporal corr. \\
\midrule
Gaussian (no inv.) & 0.511 & 0.998 & 1.279 & 1.459 & 1.000 & $-$0.001 & 0.000 \\
Euler & 0.062 & 0.110 & 0.134 & 0.143 & 0.891 & 0.020 & 0.026 \\
Heun & 0.057 & 0.099 & 0.121 & 0.130 & 0.911 & 0.019 & 0.026 \\
IFE & 0.043 & 0.076 & 0.094 & 0.103 & 0.932 & 0.017 & 0.025 \\
Fixed-point ($N{=}2$) & \textbf{0.026} & \textbf{0.044} & \textbf{0.053} & \textbf{0.058} & 0.960 & 0.016 & 0.023 \\
Fixed-point ($N{=}4$) & 0.029 & 0.049 & 0.060 & 0.066 & \textbf{0.982} & \textbf{0.014} & \textbf{0.021} \\
\bottomrule
\end{tabular}
\end{table}

\section{Trajectory error of Gaussian noising}
\label{app:traj}
Let $\boldsymbol{\epsilon}^\star_t=(\mathbf{z}^\star_t-\sqrt{\bar\alpha_t}\mathbf{z}_0)/\sqrt{1-\bar\alpha_t}$ be the noise implied by the reference. Gaussian noising with an independent $\boldsymbol{\epsilon}'$ gives $\hat{\mathbf{z}}_t-\mathbf{z}^\star_t=\sqrt{1-\bar\alpha_t}(\boldsymbol{\epsilon}'-\boldsymbol{\epsilon}^\star_t)$, so
\begin{equation}
  \mathbb{E}\|\hat{\mathbf{z}}_t-\mathbf{z}^\star_t\|^2=(1-\bar\alpha_t)\big(d+\|\boldsymbol{\epsilon}^\star_t\|^2\big)\approx2d(1-\bar\alpha_t).
\end{equation}
If the latent coordinates have roughly unit variance, $\|\mathbf{z}^\star_t\|^2\approx d$, and the relative error is $\mathcal{E}(t)\approx\sqrt{2(1-\bar\alpha_t)}$. It grows with $t$ and saturates near $\sqrt2\approx1.41$, close to the measured terminal error of 1.46. The error does not mean that forward-noised latents are distributionally wrong. It means that an independent draw is uncorrelated with the noise the model associates with that video.

\section{Probe training and reproducibility}
All the probes are trained with Adam optimizer, learning rate $10^{-4}$ and batch size 16 independently for every (model, mode, noise level, block, feature) combination up to 200 epochs. The training objective is the standard binary cross-entropy. Since the number of samples in the training sets is limited, we use early stopping with patience of 20 epochs and tolerance of 0.001 on AUC to terminate the training and keep the best performing probes on a held-out validation set created by splitting 20\% of the training data. For IntPhys 2 the validation set is chosen among the training folds and begins with seed 42 for the cross-validation. For Gaussian forward noising we use a single seed 0.

\section{Seed-controlled probing}
\label{app:seed}
To test whether the off-trajectory noise matters for probing, we forward-noised every IntPhys~2 video with five independent noise seeds and asked whether a probe trained on one noise draw still works on another. We use the best configuration of CogVideoX-2B (noising at timestep $t{=}600$ and layer 9, Table~\ref{tab:forward_vs_inverse}) on IntPhys~2 with forward noising using seeds $s\in\{0, 1, 2, 3, 4\}$. Evaluation uses the same scene-grouped 4-fold cross-validation as the main experiments (\texttt{cv\_seed}$=42$). In each fold, one probe is trained per seed $i$ on seed $i$'s training videos and then scored on the held-out videos of \emph{every} seed $j$. We then report the accuracy and AUC for same- and cross-seed probing.

\begin{figure}[!ht]
\centering
\includegraphics[width=0.48\linewidth]{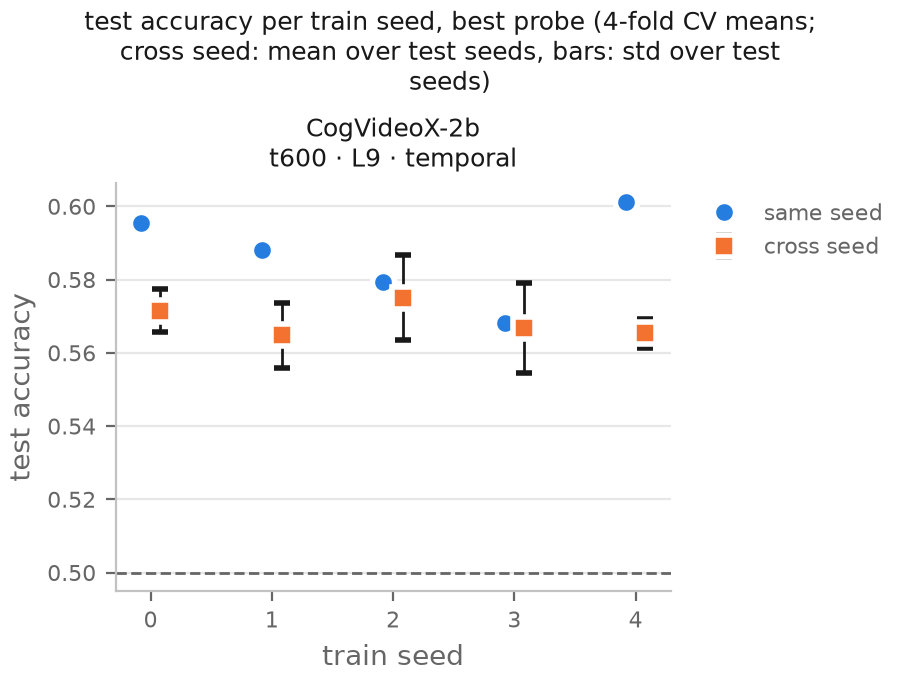}\hfill
\includegraphics[width=0.48\linewidth]{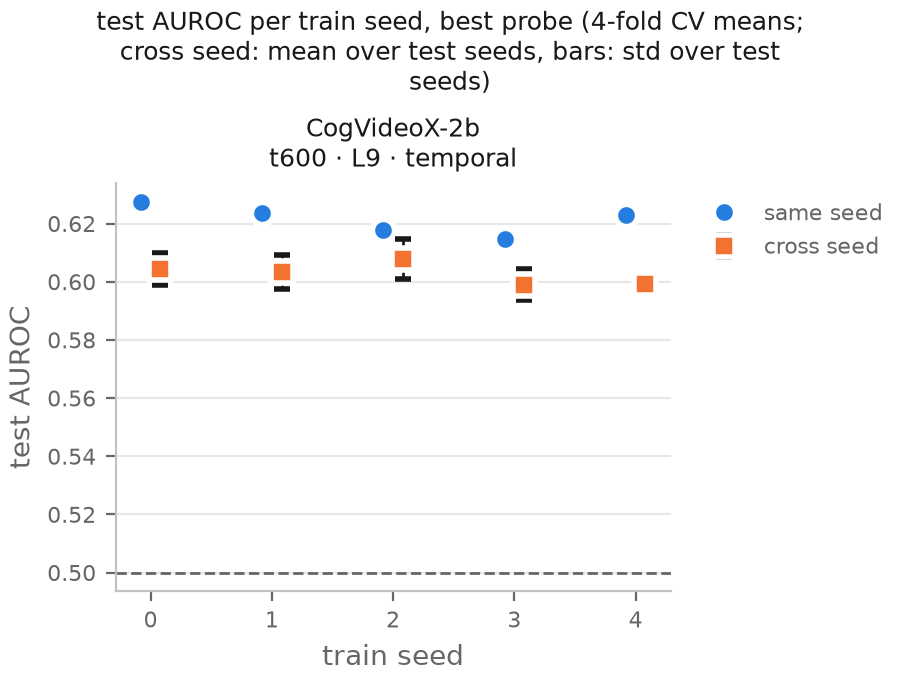}
\caption{Per training seed: same-seed score against the mean over the four other test seeds (bars: std over those test seeds). Left: accuracy. Right: AUROC.}
\label{fig:app_seed2}
\end{figure}

\begin{figure}[!ht]
\centering
\includegraphics[width=0.48\linewidth]{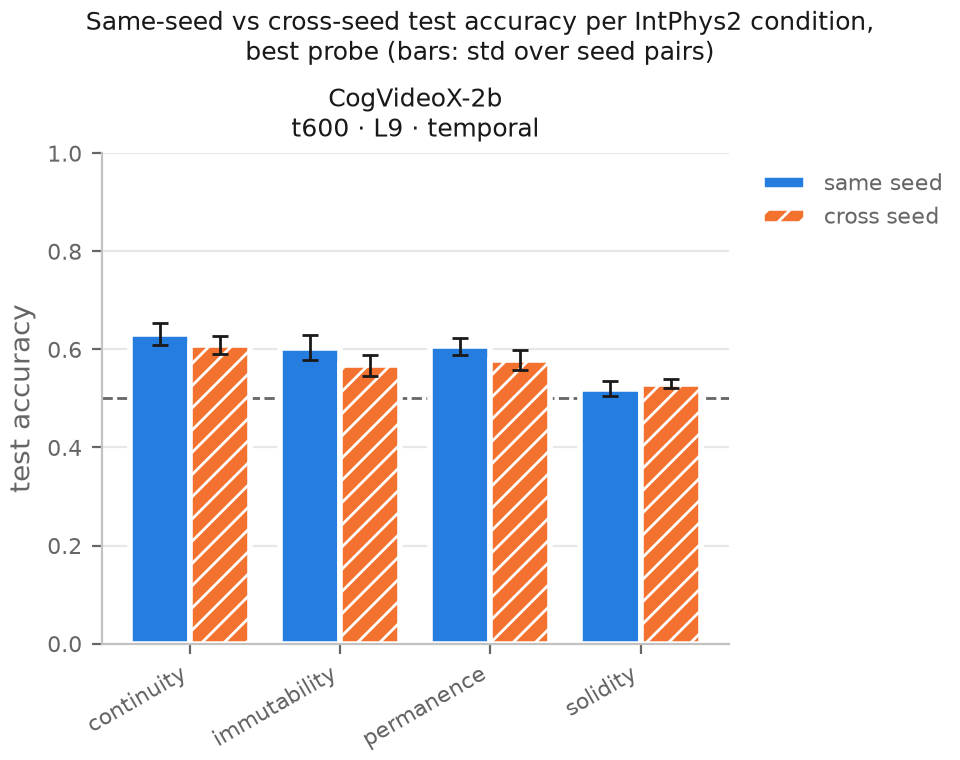}\hfill
\includegraphics[width=0.48\linewidth]{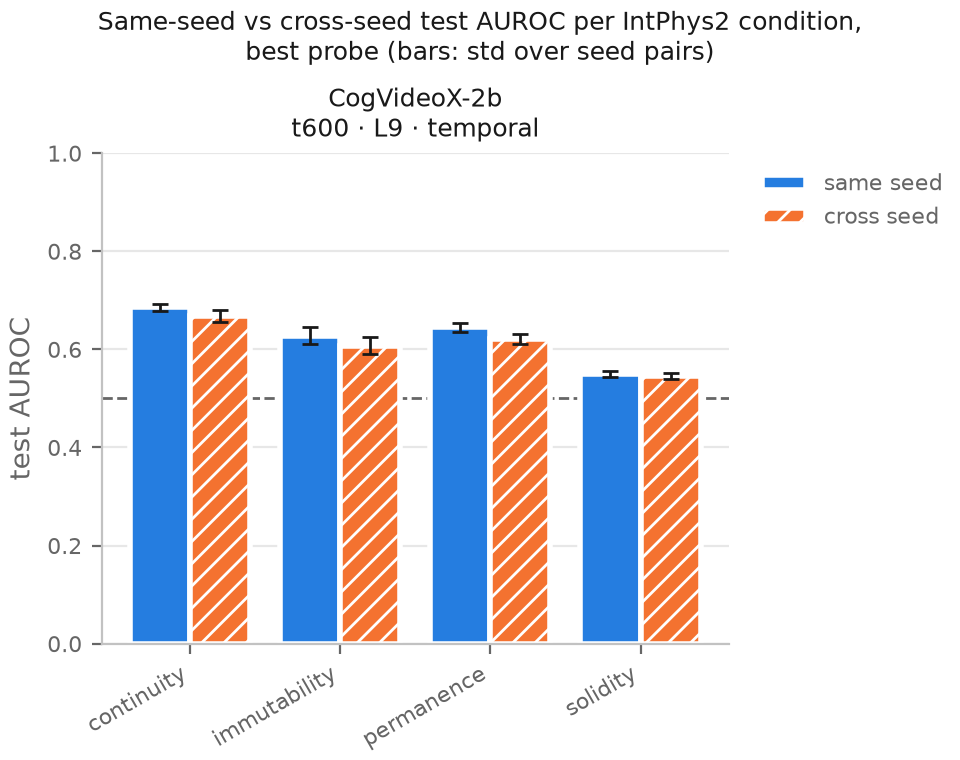}
\caption{Same-seed versus cross-seed accuracy (left) and AUROC (right) per IntPhys~2 condition (bars: std over seed pairs; dashed line: chance).}
\label{fig:app_seed_conditions}
\end{figure}

From the results (Table~\ref{tab:seed}, Table~\ref{tab:app_matrices}, Figure~\ref{fig:app_seed_conditions}, Figure~\ref{fig:app_seed2}) we conclude that different values of the seed slightly permutes the order of concept representation in the hidden dimension of tokens. As a result of which we observe a minor drop in the performance when the same probe is evaluated on cross-seeds.

\begin{table}[!ht]
\centering
\small
\caption{Seed-controlled probes on forward-noised IntPhys~2 latents (CogVideoX-2B, $t{=}600$, block 9, temporal features; scene-grouped 4-fold CV). \emph{Same}: train and test on the same noise seed ($n{=}5$ pairs); \emph{cross}: train on seed $i$, test on seed $j\neq i$ ($n{=}20$). Mean $\pm$ std over seed pairs; the last two columns give the mean fold std. ``Pos.'' counts training seeds with a positive gap $\Delta_i$.}
\label{tab:seed}
\begin{tabular}{l cc c c cc}
\toprule
 & \multicolumn{2}{c}{Mean $\pm$ seed std} & & \multicolumn{2}{c}{Fold std} \\
\cmidrule(lr){2-3}\cmidrule(lr){5-6}
Metric & Same & Cross & Gap & Same & Cross \\
\midrule
Accuracy & 0.587 $\pm$ 0.012 & 0.569 $\pm$ 0.010 & $+0.018$ & 0.024 & 0.024 \\
AUROC & 0.621 $\pm$ 0.005 & 0.603 $\pm$ 0.006 & $+0.018$ & 0.028 & 0.026 \\
\bottomrule
\end{tabular}
\end{table}

\begin{table}[!ht]
\centering
\small
\caption{Train-seed (rows) $\times$ test-seed (columns) test accuracy (left) and AUROC (right), each the mean over 4 folds. Diagonal (same seed) in bold.}
\label{tab:app_matrices}
\setlength{\tabcolsep}{4pt}
\begin{tabular}{c ccccc c ccccc}
\toprule
 & \multicolumn{5}{c}{Accuracy} & & \multicolumn{5}{c}{AUROC} \\
\cmidrule(lr){2-6}\cmidrule(lr){8-12}
train$\backslash$test & 0 & 1 & 2 & 3 & 4 & & 0 & 1 & 2 & 3 & 4 \\
\midrule
0 & \textbf{0.596} & 0.565 & 0.570 & 0.570 & 0.581 & & \textbf{0.627} & 0.606 & 0.595 & 0.608 & 0.609 \\
1 & 0.565 & \textbf{0.588} & 0.552 & 0.577 & 0.566 & & 0.604 & \textbf{0.623} & 0.594 & 0.610 & 0.605 \\
2 & 0.575 & 0.573 & \textbf{0.579} & 0.560 & 0.592 & & 0.608 & 0.607 & \textbf{0.618} & 0.598 & 0.618 \\
3 & 0.583 & 0.567 & 0.549 & \textbf{0.568} & 0.568 & & 0.603 & 0.600 & 0.590 & \textbf{0.615} & 0.603 \\
4 & 0.562 & 0.565 & 0.563 & 0.572 & \textbf{0.601} & & 0.597 & 0.600 & 0.598 & 0.602 & \textbf{0.623} \\
\bottomrule
\end{tabular}
\end{table}
\clearpage

\section{Additional probing results}

\begin{figure}[!ht]
\centering
\includegraphics[width=0.85\linewidth]{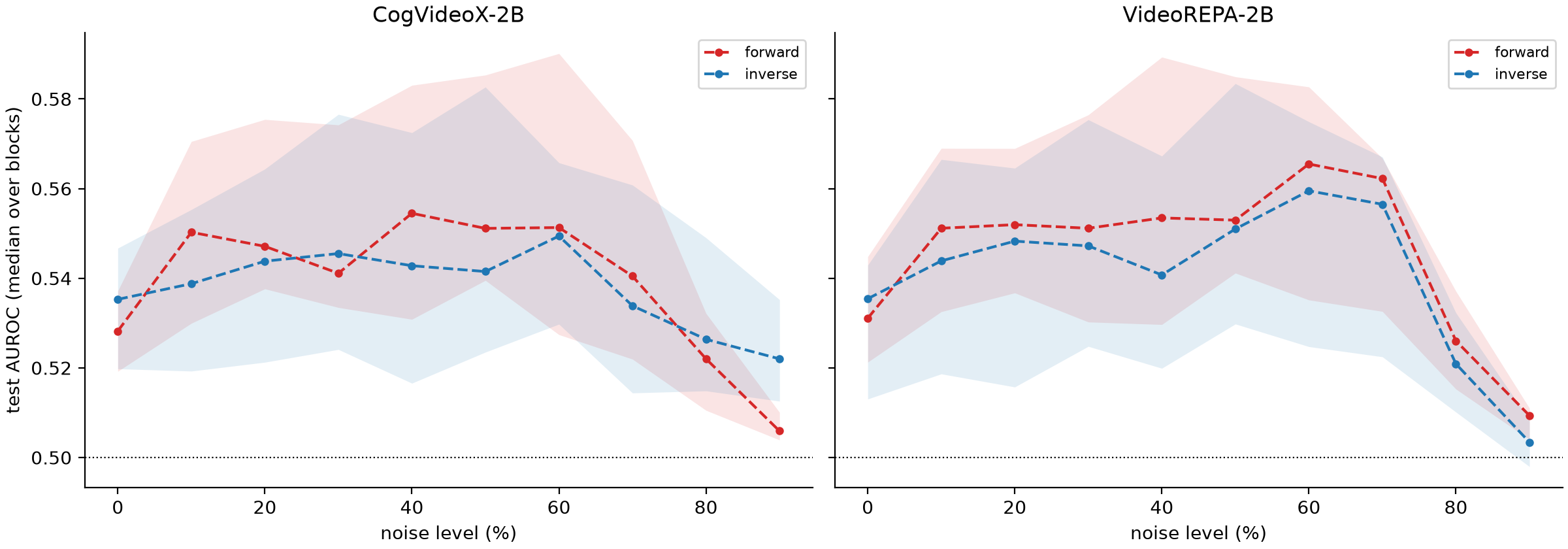}
\caption{IntPhys 2, temporal features: forward (Gaussian) vs inverse (DDIM) noising, test AUROC, median over DiT blocks per noise level, one panel per model. Shading is the interquartile range (25th--75th percentile) over blocks; dotted line: chance (0.5).}
\label{fig:forward_vs_inverse_phys2}
\end{figure}

\begin{figure}[!ht]
\centering
\includegraphics[width=0.85\linewidth]{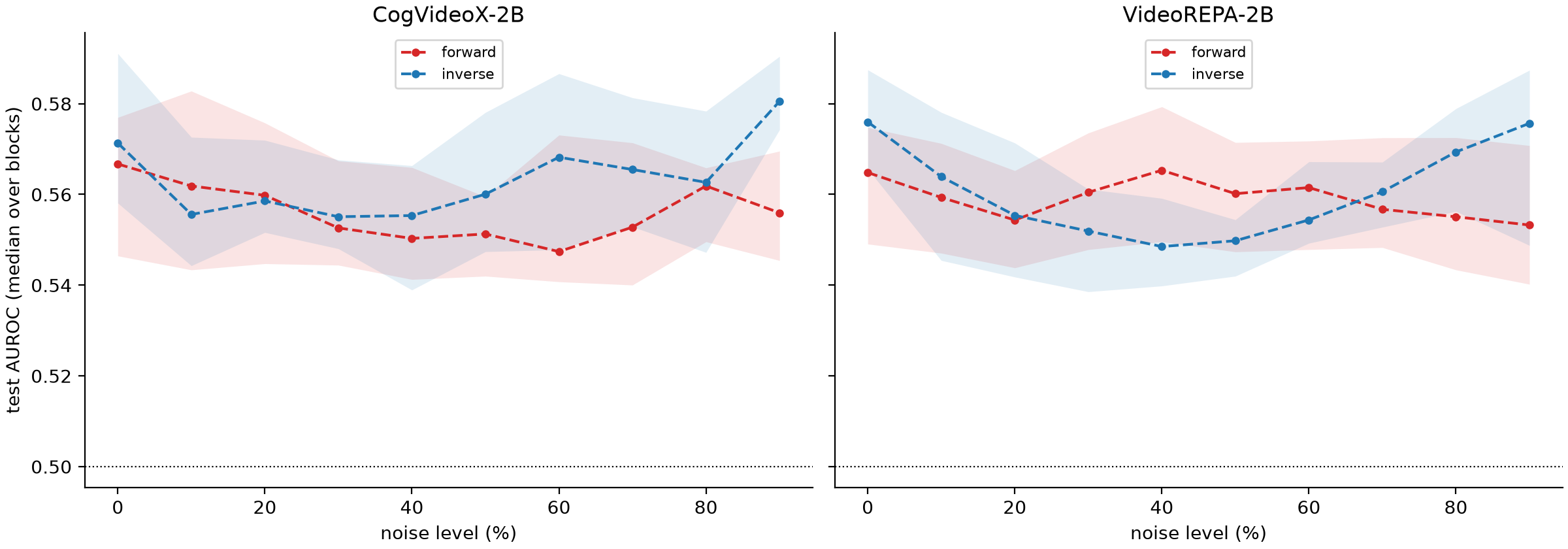}
\caption{Physion++, temporal features: forward (Gaussian) vs inverse (DDIM) noising, test AUROC, median over DiT blocks per noise level, one panel per model. Shading is the interquartile range (25th--75th percentile) over blocks; dotted line: chance (0.5).}
\label{fig:forward_vs_inverse_physion}
\end{figure}

\section{Computation resources information}
\label{app:compute}
We run all the experiments on a single NVIDIA V100 GPU (32 GB VRAM) and all times reported in the plots are on this GPU. To avoid data loading bottleneck and redundant calculations, we cache the activations of the models offline prior to training the probes. Table~\ref{tab:compute} shows the number of hours consumed to run all the experiments on the benchmarks.

% requires \usepackage{booktabs, multirow}
\begin{table}[!ht]
\centering
\caption{Compute budget (GPU hours) for each benchmark, model and noising type for the DiTs.}
\label{tab:compute}
\begin{tabular}{llrrrr}
\toprule
Benchmark & Model & \#Videos & Inverse & Forward & Total \\
\midrule
\multirow{4}{*}{IntPhys 2} & CogVideoX   & 1012 & 80 & 6 & 86 \\
                          & VideoREPA   & 1012 & 80 & 6 & 86 \\
                          & VideoMAEv2  & 1012 & -- & -- & 0.25  \\
                          & V-JEPA      & 1012 & -- & -- & 0.5  \\
\midrule
\multirow{5}{*}{Physion++} & CogVideoX  & 784 & 75 & 6 & 81 \\
                           & VideoREPA  & 784 & 75 & 6 & 81 \\
                           & VideoMAEv2 & 784 & -- & -- & 0.25  \\
                           & V-JEPA     & 784 & -- & -- & 0.5  \\
\midrule
\multicolumn{5}{r}{Total (hours)} & 335.5 \\
\multicolumn{5}{r}{Days} & 14 \\
\bottomrule
\end{tabular}
\end{table}
\clearpage

\section{Intuitive physics benchmark samples}
\begin{figure}[!ht]
\centering
\includegraphics[width=0.85\linewidth]{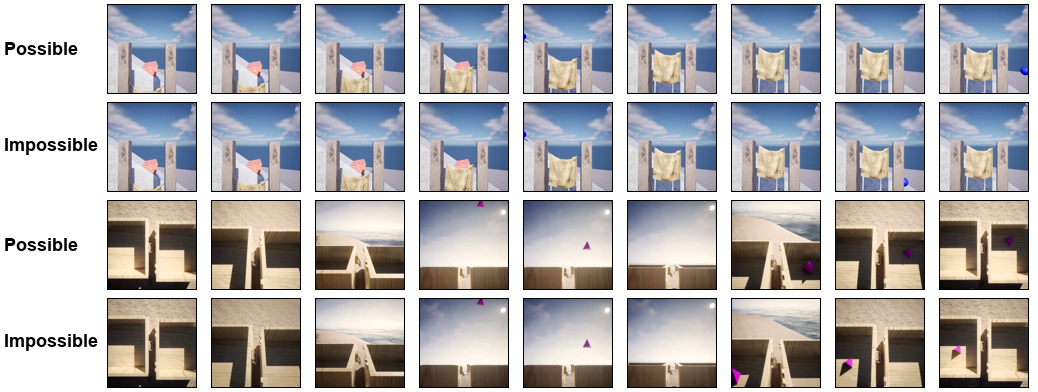}
\caption{Sample videos from the IntPhys 2 dataset. Generally, the possible and impossible video of the same scene have the source of physics causality occluded. The videos are the same up to the point of occlusion and the model needs to predict the plausibility on the next sequence of frames. E.g.,\ top two rows: A ball rolls downhill. It bounces off the ramp (possible), continues to roll down (impossible). Bottom two rows: The cone falls on the right wagon. When the camera pans up, it is present in the right wagon (possible) or present in the left wagon (impossible).}
\label{fig:intphys2_data_sample}
\end{figure}

\begin{figure}[!ht]
\centering
\includegraphics[width=0.9\linewidth]{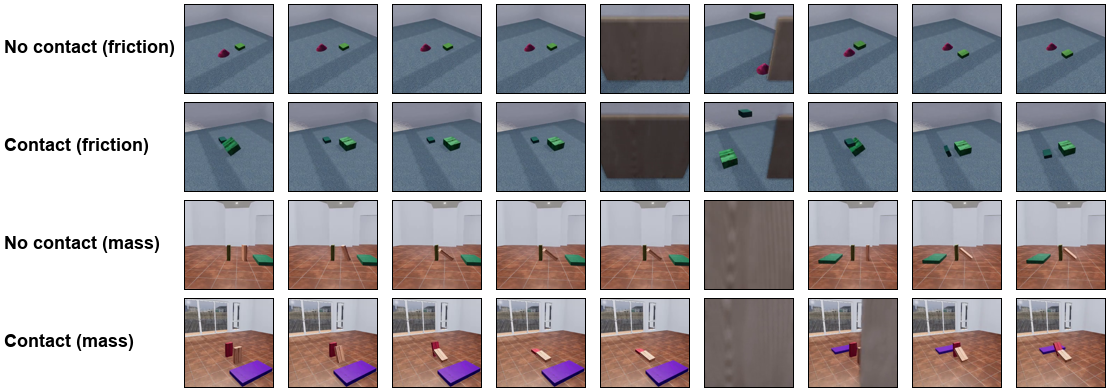}
\caption{Sample videos from Physion++. The first segment of the video consists of an action semantically depicting the latent physical properties of the objects. The scene is then occluded with a curtain and a different object is introduced. The model needs to predict if the previous object makes contact with the newly introduced object. E.g.,\ top two rows: The green cuboid slides past the cone (less friction). The newly introduced falling object makes no contact or makes contact. Bottom two rows: The domino tips or does not tip (light or heavy mass, respectively). The newly introduced object touches or does not touch the domino.}
\label{fig:physion_data_sample}
\end{figure}

\section{VideoREPA's Token Relation Distillation}
\label{app:trd}
Following~\cite{zhang2025videorepa}, let $\mathbf{y}\in\mathbb{R}^{f\times hw\times D}$ be VideoMAEv2 features of the clean video and $h_\phi(\mathbf{h}_t)$ the MLP-projected DiT hidden states of the noisy latent at block 18, interpolated to the same $(f,h,w)$. Spatial relations compare tokens within frame $d$, and temporal relations compare tokens across frames $d\neq e$:
\begin{equation}
  y^{d,i,j}_{\mathrm{sp}}=\frac{\mathbf{y}^{d,i}\cdot\mathbf{y}^{d,j}}{\|\mathbf{y}^{d,i}\|\,\|\mathbf{y}^{d,j}\|},\qquad
  y^{d,i,j,e}_{\mathrm{tm}}=\frac{\mathbf{y}^{d,i}\cdot\mathbf{y}^{e,j}}{\|\mathbf{y}^{d,i}\|\,\|\mathbf{y}^{e,j}\|},
\end{equation}
with $h_{\mathrm{sp}},h_{\mathrm{tm}}$ defined identically from the DiT features. The loss is
\begin{equation}
  \mathcal{L}_{\mathrm{TRD}}=\frac{1}{f(hw)^2}\sum_{d=1}^{f}\sum_{i,j=1}^{hw}\big|h^{d,i,j}_{\mathrm{sp}}-y^{d,i,j}_{\mathrm{sp}}\big|
  +\frac{1}{f(f-1)(hw)^2}\sum_{d\neq e}\sum_{i,j=1}^{hw}\big|h^{d,i,j,e}_{\mathrm{tm}}-y^{d,i,j,e}_{\mathrm{tm}}\big|,
\end{equation}
added to the diffusion loss as $\mathcal{L}=\mathcal{L}_{\mathrm{diff}}+\lambda\mathcal{L}_{\mathrm{TRD}}$. Differences below a margin $m$ are ignored ($m{=}0.1$ for VideoMAEv2), and the paper's ablation selects $\lambda{=}0.5$ and depth 18. TRD constrains \emph{within-video, token-level} relational structure. It does not by itself imply greater \emph{across-video} linear separability of physical plausibility, which is what our probes measure, and this may explain why alignment leaves our probes unchanged.

\end{document}